\documentclass[11pt]{article}

\usepackage[margin=1in]{geometry}
\usepackage[T1]{fontenc}
\usepackage{lmodern}
\usepackage{microtype}
\usepackage{graphicx} 
\usepackage{float}
\usepackage{amsmath} 
\usepackage{amsthm} 
\usepackage{algorithm} 
\usepackage{algpseudocode} 
\usepackage[numbers,sort&compress]{natbib}
\usepackage{url}
\usepackage{booktabs}
\usepackage{amsfonts}
\usepackage{xcolor}
\usepackage[hidelinks]{hyperref}
\newtheorem{theorem}{Theorem} 
\newtheorem{lemma}{Lemma} 
 
\newtheorem{proposition}{Proposition} 
\theoremstyle{definition} 
 
\newtheorem{assumption}{Assumption} 
\newtheorem{remark}{Remark} 
\newtheorem{example}{Example}
\algrenewcommand\algorithmicrequire{\textbf{Input:}}
\algrenewcommand\algorithmicensure{\textbf{Output:}}

\begin{document}

\title{Doubly Robust Causal Inference in Vertically Federated Data}
\author{Minh T. Phan \and Pulakesh Upadhyaya}
\date{Singapore Institute of Technology}
\maketitle

\begin{abstract} 
Estimating causal treatment effects in vertically federated data is challenging because confounders are distributed across multiple parties, each collecting different features. While most vertical federated learning methods focus on prediction, causal inference approaches and their statistical guarantees remain underdeveloped. We propose a doubly robust framework for estimating the average treatment effect (ATE) in this setting. It uses linear-kernel logistic regression for propensity scores and linear-kernel ridge regression for outcomes, computed from client-level Gram matrices sent once, so detailed covariate data are not transferred. The federated procedure solves the same estimating equations as the classical Augmented Inverse Propensity Weighted (AIPW) estimator. Under standard identification assumptions and mild regularity conditions, the nuisance estimators are consistent, yielding an efficient estimator that preserves double robustness when combined with cross-fitting. The server can also form nonlinear kernels from the same aggregated Gram matrix without further communication. On synthetic data and the Infant Health and Development Program (IHDP) benchmark, the federated ATE estimates are nearly identical to those from pooled data, regardless of sample size or number of clients. Nominal 95\% confidence intervals cover the true ATE in 94--95\% of synthetic replicates, but in only 79\% on IHDP, where the linear outcome model is misspecified. In further synthetic experiments, a low-rank approximation reproduces the estimate with about 1\% of the communication at 5,000 units, and a quadratic kernel removes most of the bias from confounding through cross-client interactions. Accurate and efficient causal inference is thus possible without centralizing raw covariates, provided that the server may hold the aggregated Gram matrix.
\end{abstract}

\section{Introduction}
Federated learning refers to a decentralized machine learning approach that enables collaboration among entities without exchanging raw data \citep{mcmahan2017communicationefficientlearningdeepnetworks}. This approach is useful when privacy laws, institutional regulations \citep{Hall2015IRB}, or ethical considerations prevent data sharing. For example, healthcare data are usually distributed among hospitals, laboratories, and insurers. Each of these entities holds information relevant to a shared objective \citep{Brisimi2018FederatedLO}.

Federated learning comes in two forms: horizontal and vertical. Horizontal federated learning, where most research currently focuses \citep{mcmahan2017communicationefficientlearningdeepnetworks}, is a paradigm in which parties have data on different individuals but share the same features. In contrast, in vertical federated learning (VFL), parties hold different features about the same individual. In predictive inference, several VFL methods have been formulated \citep{Liu_2024Vertical}, including Gram-matrix approaches for binary outcomes \citep{Li2016Vertigo,kim2021vertical, Camirand_Lemyre2026Valoris} and secure linear regression for continuous outcomes \citep{Gascon2017-ls}. Causal inference in VFL settings has received less attention. Existing work covers propensity score methods \citep{Bohn2017,Deng2020}, data collaboration quasi-experiments (DC-QE) and their double machine learning extension, which share dimension-reduced representations of the covariates \citep{Kawamata2024,Kawamata2026}, and VFCI, which trains neural networks by split learning \citep{Zhou_Huang_Xu_Hu_Chen_Wang_Jiang_2026}. A bootstrap-based dimension reduction has also been proposed for DC-QE and studied on horizontally partitioned medical data \citep{Nakayama2025}; we adapt it to vertical data in Appendix~\ref{app:comparison}. None of these reproduces the pooled doubly robust estimate exactly (Appendix~\ref{app:comparison}). Most other methods for federated treatment-effect estimation rely on horizontal data partitioning, where each party holds the same feature set but data for different individuals \citep{vo2025federated,Li2026ECOATE}, including the kernel-based FedCI \citep{Vo2022FedCI} and CausalRFF \citep{Vo2022CausalRFF}.

This is an important distinction because causal inference requires adjustment for confounding variables \citep{Robins01091994}, which is typically done by identifying sufficient adjustment sets in directed acyclic graphs using the backdoor criterion \citep{Pearl_2009}, thereby blocking non-causal paths between the treatment and the outcome. Traditional approaches claim that all necessary adjustment sets are available within a single dataset. In VFL, we assume these variables are distributed across multiple parties. As a result, nuisance functions such as propensity scores and conditional outcome models need to be estimated from features distributed across sites without sharing raw data.

In VFL for predictive modeling, parties do not transmit raw covariate data $\mathbf{X}$. Instead, they fit models using dual representations and Gram matrices, which facilitate optimization while protecting individual features. Existing methods have primarily addressed predictive tasks, emphasizing privacy-preserving model training and predictive performance \citep{Hannemann2024}, with confidence intervals available for logistic regression coefficients \citep{kim2021vertical} but not for causal effects. In contrast, this work develops a semiparametric causal inference framework for the VFL setting and establishes the large-sample properties of the resulting estimator, building on the centralized theory of the augmented inverse probability weighting (AIPW) estimator \citep{Robins01091994}.

In this paper, we introduce a doubly robust method for causal inference in VFL settings. This framework maintains data locality while preserving the doubly robust nature of treatment effect estimation. The three main contributions of this study are as follows: (i) we present a doubly robust federated method for estimating the average treatment effect (ATE) when data is partitioned vertically, (ii) we show theoretically how the objectives optimized by the federated nuisance estimators are the same as those in a centralized setting, and (iii) we show empirical evidence that the results of the federated AIPW estimator are consistent with those obtained from pooled data. The additive Gram matrix and its use in regression are known; what is new is that a single aggregation suffices for both nuisance models, every cross-fitting fold, and the held-out predictions, so the pooled AIPW estimate and its confidence interval are recovered exactly after one round of communication. We derive this for the linear kernel in fixed dimension and extend it to nonlinear kernels in Section~\ref{sec:discussion}.

Vertical partitioning also raises statistical issues that horizontal partitioning does not. Because the confounders are split, no party can adjust for confounding alone, and combining single-party analyses does not remove the bias (Appendix~\ref{app:ablations}). If the fitted models are additive across parties, confounding through cross-party interactions is missed (Appendix~\ref{app:nonlinear}). Finally, compressing the communication discards directions of the covariate space, and the estimate is biased if these contain confounders (Appendix~\ref{app:comparison}).

\section{Problem Setup}
\paragraph{Data model.} 
We assume that a single underlying mechanism $\mathcal{M}$ generates the data. In particular, let $(X,A,Y(1),Y(-1)) \sim \mathcal{M}$, where $X=(X^{(1)},\ldots,X^{(d)}) \in \mathbb{R}^{d}$ is a $d$-dimensional covariate vector, $A\in \{-1,1\}$ is a binary treatment assignment, and $Y(1)$ and $Y(-1)$ denote the potential outcomes under treatment and control, respectively. The observed outcome is $Y=\mathbb{I}\{A=1\}Y(1)+\mathbb{I}\{A=-1\}Y(-1)$, where $\mathbb{I}\{\cdot\}$ is the indicator function. We write $\langle\cdot,\cdot\rangle$ for the Euclidean inner product, $P_X$ for the distribution of $X$, and $\|f\|_{L_2(P_X)}=\{\mathbb{E}[f(X)^2]\}^{1/2}$. We observe $Z=(X,A,Y)$ for a cohort of $n$ independent and identically distributed study units, $Z_1,\ldots,Z_n$. The parameter of interest is the ATE, $\theta=\mathbb{E}[Y(1)-Y(-1)]$. To formalize the VFL setting, suppose that the covariates are distributed across $m$ clients indexed by $u\in\{1,\ldots,m\}$. Let $J_u\subseteq\{1,\ldots,d\}$ denote the set of feature coordinates observed by client $u$, and let $d_u=|J_u|$. We assume that all clients observe the same $n$ study units but possess different subsets of the covariates. Together, clients observe all available features, and each feature is held by exactly one client; that is, $\bigcup_{u=1}^{m} J_u=\{1,\ldots,d\}$ and $J_u\cap J_v=\emptyset$ for $u\neq v$. (A feature recorded by several clients is assigned to a single owner.) For the sample of $n$ study units, let $\mathbf{X}\in\mathbb{R}^{n\times d}$ denote the global data matrix, whose $i$th row $x_i^\top$ is the observed covariate vector of unit $i$. Let $ \mathbf{a}=(a_1,\ldots,a_n)^\top $ denote the observed treatment vector and $\mathbf{y}=(y_1,\ldots,y_n)^\top $ denote the observed outcome vector. Client $u$ holds only the columns indexed by $J_u$, which we denote by $\mathbf{X}_u\in\mathbb{R}^{n\times d_u}$. The treatment vector $\mathbf{a}$ and the outcome vector $\mathbf{y}$ are held by the central server (in practice, the server role can be taken by the "active" party that owns $\mathbf{a}$ and $\mathbf{y}$); clients never receive them. Since the feature sets are disjoint, $\mathbf{K} =\sum_{u=1}^{m}\mathbf{K}_u =\sum_{u=1}^{m}\mathbf{X}_u\mathbf{X}_u^\top =\mathbf{X}\mathbf{X}^\top,$ where $\mathbf{K}_u=\mathbf{X}_u\mathbf{X}_u^\top$ is the local Gram matrix of client $u$. The server can therefore obtain the global Gram matrix through a single secure aggregation of the $\mathbf{K}_u$, without receiving the underlying covariates (Section~\ref{sec:distributed}).

\begin{assumption}\label{as:model}
Heterogeneity across clients arises solely from the covariates they observe and not from differences in the study population. All clients observe the same $n$ study units, and the feature partitions satisfy $\bigcup_{u=1}^{m} J_u = \{1,\ldots,d\}$ and $J_u\cap J_v=\emptyset$ for $u\neq v$. Thus, each client observes only a subset of the covariates. Together, the clients jointly observe the complete matrix $\mathbf{X}$.
\end{assumption}   
\begin{example} Let \(\mathbf{X}\) be a global feature matrix with 4 observations and 4 covariates. Suppose two clients observe distinct subsets of these features. We define \(J_u=\{1,3\}\) and \(J_v=\{2,4\}\), which means that client \(u\) has the first and third covariates, while client \(v\) has the second and fourth covariates. The global covariate matrix is given by \[ \mathbf{X} = \begin{pmatrix} x_{11} & x_{12} & x_{13} & x_{14}\\ x_{21} & x_{22} & x_{23} & x_{24}\\ x_{31} & x_{32} & x_{33} & x_{34}\\ x_{41} & x_{42} & x_{43} & x_{44} \end{pmatrix}. \]  The datasets kept by the clients are respectively \[ \mathbf{X}_u = \begin{pmatrix} x_{11} & x_{13}\\ x_{21} & x_{23}\\ x_{31} & x_{33}\\ x_{41} & x_{43} \end{pmatrix}, \qquad \mathbf{X}_v = \begin{pmatrix} x_{12} & x_{14}\\ x_{22} & x_{24}\\ x_{32} & x_{34}\\ x_{42} & x_{44} \end{pmatrix}. \] 
\end{example}

\paragraph{Identification.}
\begin{assumption}[Identification]
Standard conditions for identifying $\theta$ \citep{Imbens2010,HernanRobins2020,Imbens_Rubin_2015}:
   \begin{itemize}
\item \textit{Consistency:} $Y=Y(A)$.
\item \textit{No interference:} a unit's potential outcomes do not depend on other units' treatments.
\item \textit{Conditional exchangeability:} For all $a \in \{-1,1\}$, $Y(a)\perp\!\!\!\perp A \mid X$.
\item \textit{Positivity:} $\varepsilon \le \pi(X) \le 1-\varepsilon$ almost surely for some $\varepsilon\in(0,1/2)$, where $\pi(X)=P(A=1\mid X)$.
\end{itemize}
\textit{Note that conditional exchangeability is assumed with respect to the complete covariate vector, which is constructed by aggregating features from all clients.}
\end{assumption}
Positivity in this strict form bounds the inverse-probability weights \citep{Lunceford2004-no} and is needed for the asymptotic variance to be finite. Whether the union of the client feature sets satisfies the backdoor criterion is a design-stage question: the causal graph is specified on variable \emph{names and definitions}, which clients can share without disclosing any values, so the adjustment set can be agreed upon (and missing confounders identified) before estimation. As in any observational study, it cannot be verified from data alone.

\section{The Proposed Framework}
Adjusting for confounding requires the full set of covariates, which no single client has access to. This section introduces a doubly robust framework for estimating the ATE without centralizing feature data. Because the nuisance estimators can be computed from client Gram matrices and match their centralized counterparts, we can construct the federated AIPW estimator and establish its consistency and double robustness.

\subsection{Distributed Estimation of the Nuisance Functions}\label{sec:distributed}

We define the objectives in terms of the data $(\mathbf{X},\mathbf{a},\mathbf{y})$. However, they can be reformulated using only the global Gram matrix $\mathbf{K}=\mathbf{X}\mathbf{X}^\top$, treatment assignments $\mathbf{a}$, and outcomes $\mathbf{y}$: the central server needs only inner products between observations \citep{kim2021vertical,Hannemann2024}. Since $\mathbf{K}=\sum_{u}\mathbf{K}_u$, each client communicates only its local Gram matrix, once, and the server then performs every optimization step as in the centralized formulation. The federated and centralized estimators are therefore algebraically equivalent (Lemma~\ref{lem:equiv} below); they differ only in how the quantities are computed and communicated.

\begin{remark}[Secure aggregation is required]\label{rem:privacy}
A plaintext local Gram matrix is not private: since $\mathbf{K}_u=\mathbf{X}_u\mathbf{X}_u^\top$ has rank at most $d_u<n$, an eigendecomposition recovers $\mathbf{X}_u$ up to an orthogonal transformation. Clients must therefore submit $\mathbf{K}_u$ through additively homomorphic encryption or secure aggregation \citep{hardy2017privatefederatedlearningvertically}, so that the server learns only the sum $\mathbf{K}$. Secure aggregation changes how $\mathbf{K}$ is computed, not its value, so all estimators and experiments below are unaffected. The aggregate $\mathbf{K}$ itself still determines $\mathbf{X}$ up to an orthogonal transformation; we discuss when releasing it is acceptable in Section~\ref{sec:discussion}.
\end{remark}

\textbf{Complexity.} Each client transmits one $n\times n$ symmetric matrix ($O(n^2)$ communication, once). The server stores $\mathbf{K}$ ($O(n^2)$ memory), each Newton step in Section~\ref{Propensity Scores} costs $O(n^3)$, and each outcome model requires one $O(|S(a)|^3)$ solve (Section~\ref{sec:outcome}); with cross-fitting these costs are incurred once per fold. For larger $n$, a rank-$r$ Nystr\"om approximation with $r\ll n$ landmark units $L$ can reduce the cost: clients share only the $n\times r$ block $\mathbf{K}_{\cdot,L}=\sum_u\mathbf{X}_u\mathbf{X}_{u,L}^\top$ of the columns of $\mathbf{K}$ indexed by $L$, where $\mathbf{X}_{u,L}$ consists of the rows of $\mathbf{X}_u$ indexed by $L$, which remains additive across clients and costs $O(nr)$ communication. The resulting rank-$r$ representation requires $O(nr)$ memory, and Newton steps and ridge solves can be implemented in $O(nr^2+r^3)$ time, which is at most $O(n^2)$ for $r\le\sqrt{n}$. For the linear kernel, $\mathbf{K}=\mathbf{X}\mathbf{X}^\top$ has rank at most $d$, and landmarks whose covariate rows span the row space of $\mathbf{X}$ make the Nystr\"om representation exact. Appendix~\ref{app:runtime} reports measured costs.

\subsection{Propensity Score Estimation} \label{Propensity Scores} 

For propensity score estimation, we fit a regularized kernel logistic regression model \citep{singh2024kernel} with $ P(A=a\mid X=x)=\frac{1}{1+\exp\{-a\langle x,\boldsymbol{\beta}\rangle\}}$. The corresponding penalized loss is $ L_{\mathrm{prop}}(\boldsymbol{\beta}) = \frac{\lambda_a}{2}\|\boldsymbol{\beta}\|_2^2 + \sum_{i=1}^n \log\!\left(1+\exp\{-a_i\langle x_i,\boldsymbol{\beta}\rangle\}\right). $ Following \citet{Minka2003KernelLogReg}, we optimize an equivalent dual formulation parameterized by $\boldsymbol{\nu}$, where $\circ$ denotes the elementwise product,

\begin{equation} \label{Beta identity} 
\boldsymbol{\beta} = \lambda_a^{-1}\mathbf{X}^\top(\boldsymbol{\nu}\circ\mathbf a). 
\end{equation} 

The dual objective, minimized over $\boldsymbol{\nu}\in(0,1)^n$, is
\[ D(\boldsymbol{\nu}) = \frac{1}{2\lambda_a}(\boldsymbol{\nu}\circ\mathbf a)^\top \mathbf{K}(\boldsymbol{\nu}\circ\mathbf a) + \sum_{i=1}^n\left[\nu_i\log\nu_i + (1-\nu_i)\log(1-\nu_i)\right], \]
which depends on the data only through the Gram matrix $\mathbf{K}=\mathbf{X}\mathbf{X}^\top$, since $ \|(\boldsymbol{\nu}\circ\mathbf a)^\top \mathbf{X}\|_2^2 = (\boldsymbol{\nu}\circ\mathbf a)^\top \mathbf{K}(\boldsymbol{\nu}\circ\mathbf a). $ At the minimizer $\boldsymbol{\nu}^*$, $\nu^*_i = P(A\neq a_i\mid X=x_i)$ under the fitted model. We use Newton's method to minimize the dual objective. The gradient and Hessian are expressed entirely in terms of the global Gram matrix $\mathbf{K}=\sum_u \mathbf{K}_u$ \citep{kim2021vertical}, which the server already holds, so every Newton iteration runs at the server without further client communication. The gradient of $D$ is
\begin{equation}
\mathbf{G} := \lambda_a^{-1}\,\mathbf{a}\circ\big(\mathbf{K}(\mathbf{a}\circ\boldsymbol{\nu})\big) + \log\!\left(\frac{\boldsymbol{\nu}}{\mathbf{1}-\boldsymbol{\nu}}\right),
\label{eq:G_formula}
\end{equation}
and the Hessian of $D$ is
\begin{equation}
\mathbf{H} := \lambda_a^{-1}\operatorname{diag}(\mathbf{a})\,\mathbf{K}\operatorname{diag}(\mathbf{a}) + \operatorname{diag}\!\left(\frac{1}{\boldsymbol{\nu}\circ(\mathbf{1}-\boldsymbol{\nu})}\right),
\label{eq:H_formula}
\end{equation}
with $\mathbf{1}$ the vector of ones and the logarithm, ratio and division in (\ref{eq:G_formula})--(\ref{eq:H_formula}) taken elementwise. The update takes the form

\begin{equation}
\label{Newton Step}
\boldsymbol{\nu}^{(k+1)} = \Pi_\delta\!\left(\boldsymbol{\nu}^{(k)} - s_k\,\mathbf{H}^{-1}\mathbf{G}\right),
\end{equation}

where $\Pi_\delta$ clips each coordinate to $[\delta,1-\delta]$ and $s_k\in(0,1]$ is a step size. The projection is a floating-point safeguard that keeps a full step ($s_k=1$) in the domain of the entropy terms. Because the entropy term acts as a barrier and $D$ is strictly convex, choosing $s_k$ by backtracking (halving from $s_k=1$ until the unclipped iterate lies in $(0,1)^n$ and $D$ decreases) yields a globally convergent damped Newton method with the same unique minimizer. Our implementation uses $s_k=1$ with $\delta=10^{-10}$ and stops once the maximum absolute dual gradient falls below $10^{-10}$, which took 14--16 iterations in all our experiments. The coefficients $\boldsymbol{\beta}$ in (\ref{Beta identity}) never need to be formed: the fitted linear predictor is $\mathbf{X}\boldsymbol{\beta}=\lambda_a^{-1}\mathbf{K}(\boldsymbol{\nu}^*\circ\mathbf{a})$, which the server evaluates directly.

\subsection{Conditional Mean Outcomes}\label{sec:outcome}

Secondly, we define the procedure for the conditional mean outcome model. Given that kernel logistic regression is used for the propensity score, it is computationally efficient to select a method that requires minimal additional computation. Employing linear-kernel ridge regression enables us to estimate the conditional mean outcome model by reusing the $\mathbf{K}$ matrix from the previous step. Accordingly, we assume the following model for the outcome: $\mathbb{E}(Y\mid X=x,A=a)=\mu_a(x) = \langle x,\boldsymbol{\gamma}(a)\rangle$.

Similar to before, we define the $\ell_2$-penalized squared loss as follows, with $S(a) := \{i : a_i = a\}$ the units receiving arm $a$. For a set $R$ of units, $\mathbf{X}_R$, $\mathbf{a}_R$ and $\mathbf{y}_R$ denote the rows of $\mathbf{X}$ and the entries of $\mathbf{a}$ and $\mathbf{y}$ indexed by $R$; thus $\mathbf{X}_{S(a)}$ and $\mathbf{y}_{S(a)}$ are the covariates and outcomes of arm $a$ (not to be confused with the potential outcome $Y(a)$ of Section 2):

\begin{equation}
L_{\mathrm{out}}(\boldsymbol{\gamma}(a)) = \lambda_y\|\boldsymbol{\gamma}(a)\|_2^2 + \sum_{i\in S(a)}(y_i - \langle x_i,\boldsymbol{\gamma}(a)\rangle)^2
\end{equation}
\begin{equation}\label{Closed form gamma}
\boldsymbol{\gamma}^*(a)=\mathbf{X}_{S(a)}^\top(\mathbf{X}_{S(a)}\mathbf{X}_{S(a)}^\top+\lambda_y \mathbf{I}_{|S(a)|})^{-1}\mathbf{y}_{S(a)}.
\end{equation}
Since the objective depends solely on inner products, the global Gram matrix computed for the propensity score step (Section \ref{Propensity Scores}) can be reused. Writing $\mathbf{K}_{R,C}$ for the submatrix of $\mathbf{K}$ with rows $R$ and columns $C$, the dual coefficients and fitted values are
\begin{equation}\label{eq:outcome_dual}
\begin{aligned}
\boldsymbol{\alpha}(a)&=(\mathbf{K}_{S(a),S(a)}+\lambda_y\mathbf{I}_{|S(a)|})^{-1}\mathbf{y}_{S(a)},\\
\hat{\boldsymbol{\mu}}_a&=\mathbf{K}_{\cdot,S(a)}\,\boldsymbol{\alpha}(a),
\end{aligned}
\end{equation}
so $\boldsymbol{\gamma}^*(a)=\mathbf{X}_{S(a)}^\top\boldsymbol{\alpha}(a)$ never needs to be formed and the server computes predictions from blocks of $\mathbf{K}$ alone.

\begin{lemma}[{Algebraic equivalence; cf.\ \citep{kim2021vertical}}]\label{lem:equiv}
Under Assumption~\ref{as:model}, for any training units $T$ and evaluation units $E$, the federated procedure returns the same $\boldsymbol{\nu}^*_T$, $\boldsymbol{\alpha}_T(a)$ and predictions $\hat\pi(x_i)$, $\hat\mu_a(x_i)$, $i\in E$, as kernel logistic and ridge regression on the pooled $\mathbf{X}$. Hence $\hat\theta_{\mathrm{AIPW}}$ equals the pooled AIPW estimate on the same folds, for every $m$ and partition $\{J_u\}$.
\end{lemma}
\begin{proof}
Disjointness of the $J_u$ gives $\sum_u\mathbf{X}_u\mathbf{X}_u^\top=\mathbf{X}\mathbf{X}^\top$. The objective $D$ and (\ref{eq:G_formula})--(\ref{eq:H_formula}), the system (\ref{eq:outcome_dual}), and the predictions $\lambda_a^{-1}\mathbf{K}_{E,T}(\boldsymbol{\nu}^*_T\circ\mathbf{a}_T)$, $\mathbf{K}_{E,S(a)\cap T}\boldsymbol{\alpha}_T(a)$ involve $\mathbf{X}$ only through blocks of $\mathbf{K}$; $D$ is strictly convex and the ridge system positive definite, so both solutions are unique.
\end{proof}

\subsection{Federated Doubly Robust Estimation}
Given the efficient influence function (EIF) of the ATE \citep{Hines_2022}, we construct the AIPW estimator \citep{chernozhukov2018double}. The federated estimator relies on the aggregated nuisance predictions to solve the estimating equation \citep{Robins01091994}:

\begin{equation} \label{eq:AIPW} \begin{split} \hat{\theta}_{\mathrm{AIPW}} =&\; \frac1n\sum_{i=1}^n \Bigg[ \hat \mu_1(x_i)-\hat \mu_{-1}(x_i) \\ &\qquad + \frac{\mathbb{I}\{a_i=1\}} {\hat\pi(x_i)} \bigl(y_i-\hat \mu_1(x_i)\bigr) \\ &\qquad - \frac{\mathbb{I}\{a_i=-1\}} {1-\hat\pi(x_i)} \bigl(y_i-\hat \mu_{-1}(x_i)\bigr) \Bigg]. \end{split} \end{equation}

Here $\hat\pi$ and $\hat \mu_a$ are the fitted estimates of $\pi(x)=P(A=1 \mid X=x)$ and $\mu_a(x)$, and $\mathbb{I}$ is the indicator function. Since $P(A=-1\mid X=x)=1-\pi(x)$, the control arm is weighted by $1/(1-\hat\pi)$. We write $\phi(Z;\pi,\mu)$, with $\mu=(\mu_1,\mu_{-1})$, for the bracketed summand in (\ref{eq:AIPW}) evaluated at generic nuisance functions, so that $\hat\theta_{\mathrm{AIPW}}=n^{-1}\sum_i\phi(Z_i;\hat\pi,\hat\mu)$ and $\psi(Z;\pi,\mu)=\phi(Z;\pi,\mu)-\theta$ is the EIF. By Lemma~\ref{lem:equiv}, every component of $\hat{\theta}_{\mathrm{AIPW}}$ is computed from the Gram matrix alone, without access to the complete feature matrix $\mathbf{X}$ \citep{kim2021vertical}, and equals its pooled counterpart.

Under the conditions of Section~\ref{sec:nuisance_consistency} and cross-fitting, the resulting estimator inherits the asymptotic properties of the corresponding centralized AIPW estimator, including semiparametric efficiency when both nuisance models are correctly specified (Proposition~\ref{prop:consistency}). Cross-fitting, which evaluates the nuisance functions only on observations held out from their training, is what delivers these guarantees \citep{chernozhukov2018double}.

\subsection{Doubly Robust VFL Causal Inference Algorithm}
Algorithm~\ref{alg:vfl_causal} summarizes the procedure. Throughout, for index sets $R$ and $C$ of units, $\mathbf{K}_{R,C}$ denotes the submatrix of $\mathbf{K}$ with rows $R$ and columns $C$, i.e., the inner products $\langle x_i,x_j\rangle$ for $i\in R$, $j\in C$, and $\sigma(\cdot)=1/\{1+\exp(-\,\cdot\,)\}$ is the logistic function, applied elementwise.

\emph{Gram matrix (lines 1--4).} Each client computes $\mathbf{K}_u$ over all $n$ units and secure aggregation reveals only $\mathbf{K}$ (Remark~\ref{rem:privacy}). This is the only communication: nothing is sent back, so no client learns $\mathbf{K}$, $\mathbf{a}$, $\mathbf{y}$, or the other clients' inner products.

\emph{Cross-fitting (lines 5--15).} The server splits the units into $F$ folds; $\hat\pi_E$ and $\hat\mu_{a,E}$ denote the vectors of predictions for the units in $E$. For each fold, $E$ is the held-out set and $T=E^{\mathsf{c}}$ the remaining training units, and both nuisance models are fit on $T$ alone, using only the training block $\mathbf{K}_{T,T}$. For the propensity model (lines 7--11), Newton's method (\ref{Newton Step}) gives the dual solution $\boldsymbol{\nu}^*_T$. For the outcome models (line 12), the ridge dual coefficients $\boldsymbol{\alpha}_T(a)$ of (\ref{eq:outcome_dual}) are computed from the training units in arm $a$, $S_T(a)=\{i\in T: a_i=a\}$.

\emph{Prediction on held-out units (lines 13--14).} By (\ref{Beta identity}), $\boldsymbol{\beta}=\lambda_a^{-1}\mathbf{X}_T^\top(\boldsymbol{\nu}^*_T\circ\mathbf{a}_T)$, so the propensity logit of a held-out unit $i\in E$ is $\langle x_i,\boldsymbol{\beta}\rangle=\lambda_a^{-1}\sum_{j\in T}\langle x_i,x_j\rangle\,\nu^*_j a_j$: a weighted sum of its inner products with the training units. Stacking over $i\in E$ gives line 13; likewise $\boldsymbol{\gamma}(a)=(\mathbf{X}_{S_T(a)})^\top\boldsymbol{\alpha}_T(a)$ gives line 14. The server reads these inner products off $\mathbf{K}_{E,T}$ and never forms the coefficients.

\emph{Estimation (line 16).} After all folds, every unit has an out-of-fold prediction $\hat\pi(x_i)$, $\hat\mu_1(x_i)$, $\hat\mu_{-1}(x_i)$, and the server computes $\hat\theta_{\mathrm{AIPW}}$ by (\ref{eq:AIPW}).
\begin{algorithm}[!htbp]
\caption{Vertical Federated Causal Inference}
\label{alg:vfl_causal}
\begin{algorithmic}[1]
\Require $m$ clients with local data $\mathbf{X}_u$, treatment $\mathbf{a}$, outcome $\mathbf{y}$. Hyperparameters $\lambda_a, \lambda_y$, clipping level $c$.
\Ensure Estimated ATE $\hat{\theta}_{\mathrm{AIPW}}$

\Statex \textbf{Phase 1: Distributed Nuisance Estimation}
 \For{client $u \in \{1, \dots, m\}$ \textbf{in parallel}}
 \State Compute $\mathbf{K}_u = \mathbf{X}_u\mathbf{X}_u^\top$ over all $n$ units
 \EndFor
 \State \textbf{Secure aggregation:} Server gets $\mathbf{K}=\sum_{u}\mathbf{K}_u$
 \State \textbf{Server:} Split $\{1,\dots,n\}$ into folds $E_1,\dots,E_F$
 \For{$f=1,\dots,F$: $E=E_f$, $T=E_f^{\mathsf{c}}$}
 \State \textbf{Server:} Initialize $\boldsymbol{\nu}^{(0)}$ on $T$
 \Repeat
 \State Compute $\mathbf{G}$, $\mathbf{H}$ by (\ref{eq:G_formula})--(\ref{eq:H_formula}) using $\mathbf{K}_{T,T}$, $\mathbf{a}_T$
 \State Update $\boldsymbol{\nu}$ by (\ref{Newton Step})
 \Until{convergence; call the result $\boldsymbol{\nu}^*_T$}
 \State \textbf{Server:} $\boldsymbol{\alpha}_T(a)$ by (\ref{eq:outcome_dual}) on $S_T(a)$, each $a$
 \State \textbf{Server:} $\hat{\pi}_E \leftarrow \sigma\big(\lambda_a^{-1}\mathbf{K}_{E,T}(\boldsymbol{\nu}^*_T\circ\mathbf{a}_T)\big)$, clipped to $[c,1-c]$
 \State \textbf{Server:} $\hat{\mu}_{a,E} \leftarrow \mathbf{K}_{E,S_T(a)}\,\boldsymbol{\alpha}_T(a)$, each $a$
 \EndFor

\Statex \textbf{Phase 2: EIF Aggregation}
 \State \textbf{Server:} $\hat{\theta}_{\mathrm{AIPW}}$ by (\ref{eq:AIPW}) from the out-of-fold $\hat\pi$, $\hat\mu_1$, $\hat\mu_{-1}$
\end{algorithmic}

\end{algorithm}

\subsection{Double Robustness Property}
A key feature of the AIPW estimator is its \emph{double robustness}. If either the propensity score model $\pi$ or the conditional outcome model $\mu_a$ is correct, the estimator is consistent for the ATE, as shown by \citet{Kurz2022-yv}. When the propensity score is correct, the inverse-probability weighting terms adjust for treatment assignment, even if the outcome model is wrong; if the outcome model is correct, the residual terms average out to zero.

\begin{theorem}[{Double robustness; \citep{Bang2005DR,Kurz2022-yv}}]\label{thm:dr}  Let Assumption~2 hold, and let $\bar\pi$ and $\bar\mu_a$ be any functions with $\varepsilon\le\bar\pi\le1-\varepsilon$, with $Y$ and $\bar\mu_a(X)$ square integrable. If either $ \bar{\pi}=\pi $ or $ \bar \mu_a=\mu_a$ for $a\in \{-1,1\}$, then the AIPW estimating function is unbiased at the population level: $\mathbb{E}[\phi(Z;\bar\pi,\bar\mu)]=\theta = \mathbb{E}[Y(1)-Y(-1)]$. Consequently, if $\varepsilon\le\hat\pi\le1-\varepsilon$ and the cross-fitted $\hat\pi$ and $\hat\mu_a$ converge in $L_2(P_X)$ to limits $\bar\pi,\bar\mu_a$ of which at least one is correct, then $\hat\theta_{\mathrm{AIPW}}\xrightarrow{p}\theta$.

\end{theorem}

\begin{proof}
The population statement is the double-robustness property proved in \citet[Appendix~B]{Kurz2022-yv}. Explicitly, under Assumption~2, conditioning on $X$ gives $\mathbb{E}[\phi(Z;\bar\pi,\bar\mu)]=\theta+b(\bar\pi,\bar\mu)$ with
\begin{equation}\label{eq:dr_bias}
b(\bar\pi,\bar\mu)=\mathbb{E}\!\left[\{\pi(X)-\bar\pi(X)\}\left\{\frac{\mu_1(X)-\bar\mu_1(X)}{\bar\pi(X)}+\frac{\mu_{-1}(X)-\bar\mu_{-1}(X)}{1-\bar\pi(X)}\right\}\right],
\end{equation}
which is zero if $\bar\pi=\pi$ or $\bar\mu_a=\mu_a$ for both $a$. For consistency, condition on the data used to train the nuisance estimates of a fold, as in \citet{chernozhukov2018double}. The held-out units are then independent of $(\hat\pi,\hat\mu)$, so the fold average of $\phi(Z_i;\hat\pi,\hat\mu)$ has mean $\theta+b(\hat\pi,\hat\mu)$ and variance $O_P(n^{-1})$, since $\hat\pi$ is bounded away from 0 and 1 and $Y$ and $\hat\mu_a$ are bounded in $L_2$. By Chebyshev's inequality it differs from $\theta+b(\hat\pi,\hat\mu)$ by $o_P(1)$. By the $L_2(P_X)$ convergence of $\hat\pi$ and $\hat\mu_a$ and the Cauchy--Schwarz inequality, $b(\hat\pi,\hat\mu)\xrightarrow{p}b(\bar\pi,\bar\mu)=0$. Averaging over the fixed number of folds gives the result.
\end{proof}

By Lemma~\ref{lem:equiv}, the theorem applies to the federated estimator without change. In finite samples the plug-in estimator generally retains a small bias, since $1/\hat\pi$ is nonlinear in the fitted model. The double-robustness property protects against errors in either nuisance model but does not resolve issues with key causal assumptions, such as unmeasured confounding. Consistency fails if both models are incorrect \citep{Waernbaum2023-qe}.

\subsection{Consistency of the Federated Nuisance Estimators}\label{sec:nuisance_consistency}

To ensure asymptotic consistency of estimators for the ATE, this study employs the double machine learning approach proposed by \citet{chernozhukov2018double}. This approach requires that the nuisance functions $\pi$ and $\mu_a$ are consistently estimated using cross-fitting. It is assumed that both the logit of the propensity score $\pi(X)$ and the outcome regression functions $\mu_a(X)$ reside within a Reproducing Kernel Hilbert Space (RKHS) $\mathcal{H}$; for the linear kernel used here, $\mathcal{H}=\{x\mapsto\langle x,\mathbf{w}\rangle:\mathbf{w}\in\mathbb{R}^d\}$ is finite-dimensional.

Let $\ell(\cdot |Z)$ denote the unpenalized loss of a single observation $Z\in\mathcal{Z}$, where $\mathcal{Z}$ is the set of possible values of $Z$, logistic for the propensity model and squared for the outcome models; $L_{\mathrm{prop}}$ and $L_{\mathrm{out}}$ are penalized sums of these losses. According to the representer theorem \citep{Kimeldorf1971Representer}, our solutions to the regularized propensity and outcome estimation problems lie in the RKHS: $\operatorname{logit}\hat{\pi},\hat{\mu}_a\in \mathcal{H}$ \citep{marteauferey2019leastsquaresfastratesregularized}. The targets are assumed to lie in the same space: $\operatorname{logit}\pi,\mu_a\in \mathcal{H}$. By Lemma~\ref{lem:equiv}, the federated estimator inherits all asymptotic properties of the centralized kernel-based AIPW estimator. Specifically, consistency holds if the nuisance estimators are consistent, which we argue follows from the objective functions exhibiting generalized self-concordance in the RKHS \citep{marteauferey2019leastsquaresfastratesregularized}.

\begin{assumption}[{Generalized self-concordance; \citep{marteauferey2019leastsquaresfastratesregularized}}]
  $\forall z\in \mathcal{Z}$, the loss function $\ell(\cdot|z)$ is \textit{convex} and \textit{three times differentiable}.  There exists a subset of functions $\varphi \subset \mathcal{H}$ such that the following inequality holds: 
    $\forall q,f,h\in \mathcal{H}, |\nabla^3 \ell(q|z)[f,h,h]| \leq   \sup_{g\in \varphi} |\langle f, g\rangle_{\mathcal{H}}|\, \nabla^2\ell(q|z)[h,h]$, where $\nabla^2\ell(q|z)[h,h]$ and $\nabla^3\ell(q|z)[f,h,h]$ are the second and third derivatives of $\ell(\cdot|z)$ at $q$ in the indicated directions and $\langle\cdot,\cdot\rangle_{\mathcal{H}}$ is the inner product of $\mathcal{H}$
\end{assumption}

In addition, two technical assumptions must hold. 
\begin{assumption}[{see \citep{marteauferey2019leastsquaresfastratesregularized}}]
    There exists a constant $R\geq 0$ such that the following inequality holds almost surely over $\varphi \subset\mathcal{H}$: $\sup_{g\in \varphi} \|g\| \leq R$.
\end{assumption}

\begin{assumption}[{see \citep{marteauferey2019leastsquaresfastratesregularized}}]
    The following differentials are almost surely bounded: $|\ell(0_{\mathcal{H}}|Z)|$, $\|\nabla \ell(0_{\mathcal{H}}|Z)\|$ and $\operatorname{Tr}(\nabla^2 \ell(0_{\mathcal{H}}|Z))$.
\end{assumption}

For the linear kernel, Assumptions 3--5 are not abstract: they hold whenever the covariates and outcomes are bounded, $\|X\|\le B$ and $|Y|\le B_Y$ almost surely. The squared loss has vanishing third derivative, and the logistic loss satisfies $|\ell'''|\le\ell''$ in its scalar argument, so Assumption~3 holds with $\varphi=\{\langle X,\cdot\rangle\}$ and Assumption~4 with $R=B$ \citep{marteauferey2019leastsquaresfastratesregularized}; Assumption~5 follows from the same bounds. Because $\mathcal{H}$ is $d$-dimensional, the capacity condition of \citet{marteauferey2019leastsquaresfastratesregularized} holds trivially (the effective dimension is at most $d$), and their source condition reduces to correct specification of the linear models.

Since $L_{\mathrm{prop}}$ and $L_{\mathrm{out}}$ are unscaled sums over $n$ observations, a penalty $\lambda$ corresponds to level $\lambda/n$ for the averaged risk; for well-specified models, we derive the following rates from standard results for penalized M-estimators \citep{Van_de_Geer2000-og,pmlr-v23-hsu12}.

\begin{proposition}[Regularized estimation rates]
\label{Reg Estimation Rates}
Let $d$ be fixed, let Assumptions 1--2 hold, let $\|X\|\le B$ and $|Y|\le B_Y$ almost surely (so that Assumptions 3--5 hold), let $\mathbb{E}[XX^\top\mid A=a]$ be positive definite for $a\in\{-1,1\}$, and suppose the models are well specified: $\operatorname{logit}\pi(x)=\langle x,\boldsymbol{\beta}_0\rangle$ and $\mu_a(x)=\langle x,\boldsymbol{\gamma}_0(a)\rangle$. If $\lambda_a,\lambda_y=O(\sqrt{n})$ in the unscaled losses (in particular, if they are held fixed), then
$$\|\hat{\pi}-\pi\|_{L_2(P_X)},\ \|\hat{\mu}_a - \mu_a\|_{L_2(P_X)} =O_P(n^{-1/2}),$$
so that $\|\hat{\pi}-\pi\|_{L_2(P_X)}\,\|\hat{\mu}_a-\mu_a\|_{L_2(P_X)}=o_P(n^{-1/2})$.
\end{proposition}

\begin{proof}
Write $\hat{\boldsymbol\beta}$ and $\hat{\boldsymbol\gamma}(a)=\boldsymbol\gamma^*(a)$ for the minimizers of $L_{\mathrm{prop}}$ and $L_{\mathrm{out}}$. Without the penalty, they are the maximum-likelihood and least-squares estimators of correctly specified parametric models whose information matrices, $\mathbb{E}[\pi(1-\pi)XX^\top]$ and $\mathbb{E}[\mathbb{I}\{A=a\}XX^\top]$, are positive definite by positivity and the assumption on $\mathbb{E}[XX^\top\mid A=a]$; such M-estimators are $\sqrt{n}$-consistent \citep{Van_de_Geer2000-og,pmlr-v23-hsu12}. The penalty adds $(\lambda/n)\boldsymbol\beta$ to the averaged score, a perturbation of order $\lambda/n=O(n^{-1/2})$; since the Hessian is bounded away from zero near the true parameter, it moves the solution by $O_P(n^{-1/2})$. Hence $\|\hat{\boldsymbol\beta}-\boldsymbol\beta_0\|$ and $\|\hat{\boldsymbol\gamma}(a)-\boldsymbol\gamma_0(a)\|$ are $O_P(n^{-1/2})$. Finally, since $\sigma$ is $\tfrac14$-Lipschitz and $\|X\|\le B$, $\|\hat\pi-\pi\|_{L_2(P_X)}\le\tfrac B4\|\hat{\boldsymbol\beta}-\boldsymbol\beta_0\|$ and $\|\hat\mu_a-\mu_a\|_{L_2(P_X)}\le B\|\hat{\boldsymbol\gamma}(a)-\boldsymbol\gamma_0(a)\|$, so the product of the two errors is $O_P(n^{-1})=o_P(n^{-1/2})$.
\end{proof}

For a general (infinite-dimensional) RKHS, Corollary~4 of \citet{marteauferey2019leastsquaresfastratesregularized} with averaged-loss regularization $\lambda/n=\Theta(n^{-1/2})$ only yields squared errors of order $n^{-1/2}$, i.e., $L_2$ errors of order $n^{-1/4}$; this suffices for consistency of the ATE but not for the product-rate condition below, which then requires stronger source and capacity conditions \citep{Cucker2001-zb,Steinwar2009RatesRidge,SteinwartIngo2012MToG,Solo2023-bc,Tibshirani2019Nonparametric}. Fixed $d$ also matters: if $d$ grows proportionally to $n$, these guarantees can fail \citep{yadlowsky2022,celentano2023}.

By Proposition \ref{Reg Estimation Rates}, the sufficient conditions for consistency and asymptotic normality of the cross-fitted AIPW estimator are met.

\begin{proposition}[{Consistency and asymptotic normality; \citep[Thm.~5.1]{chernozhukov2018double}}]\label{prop:consistency}
Suppose Assumption~2 and the boundedness conditions of Proposition~\ref{Reg Estimation Rates} hold, $\varepsilon\le\hat\pi\le1-\varepsilon$ with probability tending to one, the cross-fit nuisance estimators $\hat{\pi},\hat{\mu}_a$ are consistent in $L_2(P_X)$, and the product of their errors is $o_P(n^{-1/2})$, as established in Proposition~\ref{Reg Estimation Rates}. Then $\hat{\theta}_{\mathrm{AIPW}}\xrightarrow[]{p}\theta$ and
$\sqrt{n}(\hat{\theta}_{\mathrm{AIPW}}-\theta)\xrightarrow{d}\mathcal{N}(0,V)$, where $V=\mathbb{E}[\psi(Z;\pi,\mu)^2]$ is the variance of the EIF, i.e., the semiparametric efficiency bound. With $\hat V=n^{-1}\sum_i\{\phi(Z_i;\hat\pi,\hat\mu)-\hat\theta_{\mathrm{AIPW}}\}^2$, the interval $\hat\theta_{\mathrm{AIPW}}\pm1.96\sqrt{\hat V/n}$ has asymptotic coverage 95\% when $V>0$.
\end{proposition}

\begin{proof}
We follow the cross-fitting argument of \citet[Theorems~3.1 and~5.1]{chernozhukov2018double}. Conditionally on the training data of a fold, the average of $\phi(Z_i;\hat\pi,\hat\mu)-\phi(Z_i;\pi,\mu)$ over the held-out units has mean $b(\hat\pi,\hat\mu)$, and by (\ref{eq:dr_bias}) and the Cauchy--Schwarz inequality
\[
|b(\hat\pi,\hat\mu)|\le\varepsilon^{-1}\,\|\hat\pi-\pi\|_{L_2(P_X)}\sum_{a}\|\hat\mu_a-\mu_a\|_{L_2(P_X)}=o_P(n^{-1/2}).
\]
Since $|Y|\le B_Y$, its conditional variance is at most a constant times $n^{-1}\big(\|\hat\pi-\pi\|^2_{L_2(P_X)}+\sum_a\|\hat\mu_a-\mu_a\|^2_{L_2(P_X)}\big)=o_P(n^{-1})$. By Chebyshev's inequality, replacing $(\pi,\mu)$ by its estimate therefore changes the average by $o_P(n^{-1/2})$, and over the fixed number of folds
\[
\sqrt n(\hat\theta_{\mathrm{AIPW}}-\theta)=\frac1{\sqrt n}\sum_{i=1}^n\psi(Z_i;\pi,\mu)+o_P(1).
\]
The central limit theorem gives the limit $\mathcal{N}(0,V)$, and hence consistency. Because $\psi$ is the EIF \citep{Hines_2022}, $V$ is the efficiency bound. For the interval, the same bounds give $n^{-1}\sum_i\{\phi(Z_i;\hat\pi,\hat\mu)-\phi(Z_i;\pi,\mu)\}^2=o_P(1)$. By the triangle inequality in $\mathbb{R}^n$, and because centring a vector does not increase its sum of squares, $\hat V^{1/2}$ therefore differs by $o_P(1)$ from the empirical standard deviation of the $\phi(Z_i;\pi,\mu)$, which converges in probability to $V^{1/2}$ by the law of large numbers; hence $\hat V\xrightarrow{p}V$. Define the $t$-statistic, the estimation error $\hat\theta_{\mathrm{AIPW}}-\theta$ divided by its estimated standard error $\sqrt{\hat V/n}$, by
\[
t_n:=\frac{\sqrt n(\hat\theta_{\mathrm{AIPW}}-\theta)}{\hat V^{1/2}}.
\]
If $V>0$, Slutsky's theorem \citep{Slutsky1925} combines $\hat V\xrightarrow{p}V$ with the limit above:
\[
t_n=\sqrt{\frac{V}{\hat V}}\cdot\frac{\sqrt n(\hat\theta_{\mathrm{AIPW}}-\theta)}{V^{1/2}}\xrightarrow{d}\mathcal{N}(0,1).
\]
The interval contains $\theta$ exactly when $|t_n|\le1.96$. Since the standard normal distribution function $\Phi$ is continuous, $P(|t_n|\le1.96)\to2\Phi(1.96)-1\approx0.95$.
\end{proof}

\section{Experiment and Results}\label{sec:experiments}
\subsection{Experimental Setting}
We compare the federated AIPW estimator with the pooled AIPW estimator that accesses all columns; both use linear-kernel ridge outcome models and an $\ell_2$-penalized logistic propensity model. For all scenarios, we fix $\lambda_a=10$ and $\lambda_y=0.1$ in the unscaled losses; fixed penalties satisfy the condition $\lambda_a,\lambda_y=O(\sqrt{n})$ of Proposition~\ref{Reg Estimation Rates}. The covariates include an explicit, penalized intercept column, held by client~1, and the fitted propensities are clipped to $[0.01,0.99]$ in both estimators. All ATE estimates use five-fold cross-fitting, with the same folds for the federated and pooled models. The experiments test exactness of the federated procedure against the pooled estimator for $n$ up to 5,000; at $n=5{,}000$ one cross-fitted replicate (federated and pooled, five folds) takes about 40 seconds on a single machine, dominated by the $O(n^3)$ server cost of Section~\ref{sec:distributed}. For our analysis, we draw on two sources of ground-truth data.

\textit{Synthetic Data:} We consider a synthetic population comprising 50,000 observations and 20 baseline covariates. The first ten covariates are generated independently from a standard normal distribution, that is, $ X^{(1)},\ldots,X^{(10)} \sim \mathcal{N}(0,1) $, while the other ten covariates are independently drawn from a uniform distribution, $ X^{(11)},\ldots,X^{(20)} \sim \mathrm{Unif}(0,1) $. Treatment assignment is determined by a logistic propensity score model using four covariates, namely $ X^{(1)},\; X^{(6)},\; X^{(11)},\; X^{(16)} $. The outcome model is linear and includes these same four covariates as well as an extra set of outcome-specific predictors, $ X^{(2)},\; X^{(7)},\; X^{(12)},\; X^{(17)} $. $\mu_1(X) = \mu_{-1}(X) + \tau \left(1+0.5X^{(1)}-0.3X^{(6)}\right), \qquad \tau=5$. All coefficients are in Appendix~\ref{app:dgp}. The treatment effect therefore differs from individual to individual rather than representing a constant shift in the outcome model. Since \(\mathbb{E}[X^{(1)}]=\mathbb{E}[X^{(6)}]=0\), the population ATE remains approximately \(5\) (5.00 in the generated population). Each replicate of size $n\in\{100,\dots,800,1000,1500,2000,3000,4000,5000\}$ is drawn from this population by simple random sampling without replacement.

\textit{IHDP data set:} The standard Infant Health and Development Program (IHDP) semi-synthetic benchmark \citep{Hill2011BART} has 747 rows and includes 25 covariates, together with the true outcomes $\mu_{-1}$ and $\mu_1$, and thus a genuine (sample) ATE of 4.016 over all 747 units. Replicates of size $n\le 747$ are bootstrap samples drawn with replacement from the 747 units, so copies of a unit can fall in different folds; Appendix~\ref{app:coverage} shows that keeping them together changes little. For both datasets, each replicate’s target is the \emph{sample} ATE $\frac1n\sum_{i}\{\mu_1(x_i)-\mu_{-1}(x_i)\}$ of its drawn units; reported true-ATE values are these averaged over replicates.

\subsection{Results}\label{sec:results}
\begin{figure}[!htb]
\centering 
\includegraphics[width=0.9\textwidth]{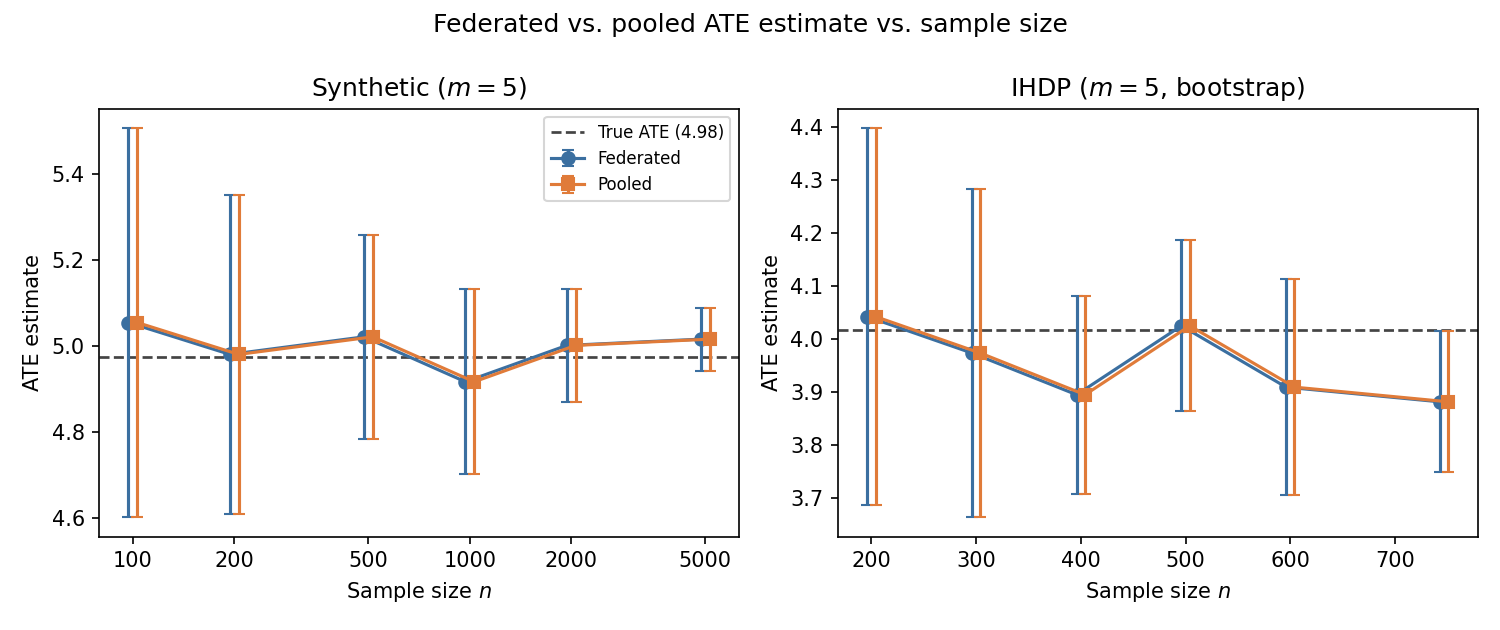} 
\caption{ATE estimates from federated and pooled methods agree closely and converge to the sample ATE as \(n\) increases, for both synthetic (left) and IHDP (right) data. With \(m=5\) clients and 5-fold cross-fitting, the targets are 4.98 (synthetic) and 4.02 (IHDP), with variability decreasing as sample size grows. Points show the mean $\pm$ 1 sd over 20 replicates; the synthetic panel (log axis) shows a subset of the sample sizes run.}
\label{fig:ate_vs_n} 
\end{figure}

\begin{figure}[!htb]\centering
\includegraphics[width=0.9\textwidth]{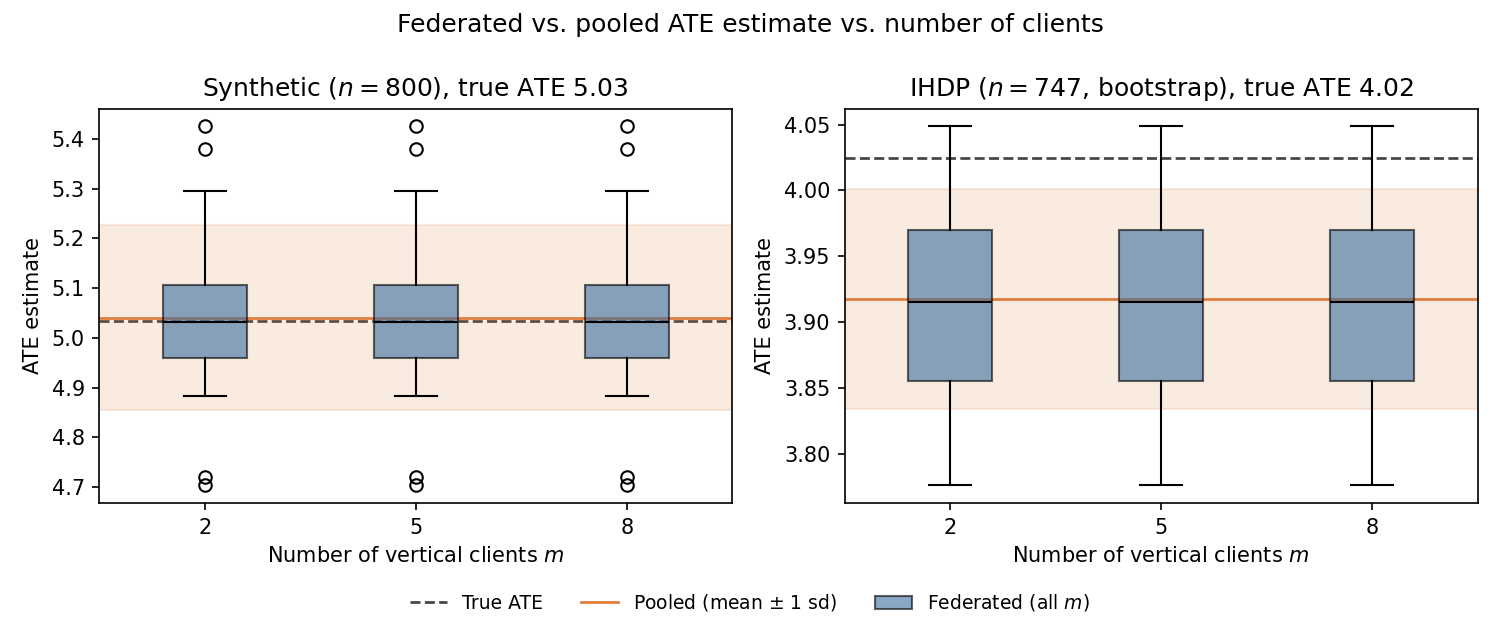}
\caption{ATE estimate vs.\ number of vertical clients $m$, at fixed sample size
($n=800$ synthetic, $n=747$ IHDP bootstrap). Dashed line: sample ATE averaged over replicates ($5.03$ synthetic, $4.02$ IHDP). Solid
line and shaded band: pooled estimate, mean $\pm$ 1 sd. Boxplots: federated estimate
over 20 paired, cross-fitted replicates per $m$ -- visually identical across $m$ (see
text) and overlapping the pooled line.}
\label{fig:ate_vs_k}
\end{figure}

Figures~\ref{fig:ate_vs_n}--\ref{fig:ate_vs_k} and Tables~\ref{tab:ate_vs_n}--\ref{tab:ate_vs_k} show that the federated and pooled AIPW estimates are indistinguishable on both datasets. As Figure~\ref{fig:ate_vs_n} illustrates, both estimators concentrate around the sample ATE as the sample size increases: on the synthetic data the replicate standard deviation falls from 0.45 at $n=100$ to 0.07 at $n=5{,}000$, and the mean bias is below 0.025 in absolute value for every $n\ge1{,}500$. Figure~\ref{fig:ate_vs_k} further shows that the ATE estimates remain unchanged as we vary the number of vertical clients from $m=2$ to $m=8$. This invariance holds because the algorithm depends on the partition only through $\mathbf{K}=\sum_u\mathbf{K}_u$ (Lemma~\ref{lem:equiv}). 

\begin{table}[!htb] 
\setlength{\tabcolsep}{3pt} 
\centering 
\small 
\begin{tabular}{lcccc} 
\toprule Dataset & $n$ & Sample ATE & Fed. bias & Max.\ $|\Delta|$ \\ 
\midrule Syn. & 5000 & 4.99 & 0.0239 & $5.9\times10^{-7}$ \\ 
IHDP & 747 & 4.03 & $-0.1458$ & $9.0\times10^{-7}$ \\ 
\bottomrule
\end{tabular} 
\caption{Mean cross-fitted ATE bias (estimate $-$ sample ATE) over the 20 replicates of Figure~\ref{fig:ate_vs_n} at the largest $n$ ($m=5$). Federated and pooled biases agree to 4 decimal places; only the federated bias is shown. In the final column, $\Delta=\hat\theta_{\mathrm{fed}}-\hat\theta_{\mathrm{pool}}$ is the difference between the federated and pooled ATE estimates in a replicate, maximized over replicates; it is at the level of the pooled solver's convergence tolerance.
} \label{tab:ate_vs_n} 
\end{table}
Tables~\ref{tab:ate_vs_n} and \ref{tab:ate_vs_k} report the bias at the largest $n$ and across $m$; federated and pooled biases coincide, so the federated pipeline reproduces, rather than approximates, the pooled estimate, as Lemma~\ref{lem:equiv} predicts. Any remaining bias is due to finite-sample effects, regularization and, for IHDP, model misspecification, rather than to anything related to federation itself. In IHDP the control-arm response surface is nonlinear (a linear fit of $\mu_{-1}$ has $R^2\approx0.92$; $\mu_1$ is exactly linear), so the control-arm outcome model is misspecified and, by Theorem~1, consistency rests on the propensity model, in line with the larger IHDP bias. Appendix~\ref{app:ablations} reports ablations on client dropout, double robustness and regularization. Appendices~\ref{app:coverage}--\ref{app:runtime} report confidence-interval coverage (94--95\% on the synthetic data for nominal 95\% intervals), comparisons with low-rank approximations, DC-QE and VFCI, nonlinear response surfaces, privacy noise, and computation time.

\begin{table}[!htb]
\setlength{\tabcolsep}{3pt} 
\centering 
\small 
\begin{tabular}{lrr}
\toprule
Dataset & Fed. bias & Pool bias\\
\midrule
Synthetic & $0.0069$ & $0.0069$ \\
IHDP & $-0.1071$ & $-0.1071$ \\
\bottomrule
\end{tabular}
\caption{Cross-fitted federated ATE bias (estimate $-$ sample ATE), averaged over the 20 replicates of Figure~\ref{fig:ate_vs_k} ($n=800$ synthetic, $n=747$ IHDP; a separate draw from Table~\ref{tab:ate_vs_n}); identical across $m=2,5,8$ and to the pooled bias.}
\label{tab:ate_vs_k}
\end{table}

\section{Discussion}\label{sec:discussion} This study demonstrates that doubly robust causal inference can be achieved in VFL settings without sharing raw covariate data. In this framework, kernel ridge and kernel logistic regression models for nuisance estimation use aggregated Gram matrices, enabling clients to jointly perform AIPW estimation while keeping features decentralized. By Lemma~\ref{lem:equiv}, vertical partitioning introduces no additional estimation error.

The proposed framework relies on several simplifying assumptions. It presumes all participating clients observe the same individuals and that record linkage across clients is exact. A linear kernel is used for nuisance function estimation, which restricts the nuisance models to be linear in the covariates (or in features the clients compute locally). The construction, however, extends without further communication to any kernel that is a function of inner products. Polynomial kernels are elementwise functions of $\mathbf{K}$, and the Gaussian kernel depends only on $\|x_i-x_j\|^2=\mathbf{K}_{ii}+\mathbf{K}_{jj}-2\mathbf{K}_{ij}$, so the server can form either from the same aggregate and capture interactions between features of different clients (Appendix~\ref{app:nonlinear}). Lemma~\ref{lem:equiv} then holds with the new kernel; Proposition~\ref{Reg Estimation Rates} applies to polynomial kernels, whose feature space has fixed dimension, and the general-RKHS theory of Section~\ref{sec:nuisance_consistency} to the Gaussian kernel. The analysis also depends on standard causal inference assumptions, including consistency, positivity, and conditional exchangeability. As is typical in observational studies, the approach does not account for unmeasured confounding.

A major limitation is that the framework assumes sharing the aggregated Gram matrix is allowed. Plaintext local Gram matrices reveal each client's covariates up to rotation (Remark~\ref{rem:privacy}), so secure aggregation, as used in \citep{kim2021vertical,hardy2017privatefederatedlearningvertically}, is required. Even then, $\mathbf{K}$ determines $\mathbf{X}$ up to an orthogonal transformation. Releasing it is acceptable only if the server is honest but curious, does not collude with clients, is bound by a data-use agreement, and holds no covariates of known units: a server that knows the covariates of enough units can solve for the transformation and recover everyone's, and sparse or binary covariates make it easier to guess. Appendix~\ref{app:privacy} lists the attacks and shows that differential privacy noise on $\mathbf{K}$ strong enough for a formal guarantee destroys the estimate, so stronger protection would require running the server's computation itself under encryption. The exact method's $O(n^3)$ cost becomes a bottleneck for large cohorts, especially under homomorphic encryption; the Nystr\"om reduction of Section~\ref{sec:distributed} or random Fourier features address this. Our experiments verify exactness for $n$ up to 5,000; evaluation on larger benchmarks such as the Atlantic Causal Inference Conference (ACIC) data challenge \citep{Dorie2019ACIC} and Twins \citep{Louizos2017CEVAE}, and comparison with nonlinear VFL methods such as tree boosting or split neural networks as nuisance estimators, are left for future work, as are more complex causal estimands.

\subsection*{Code availability}
The code and results for all experiments are available at \url{https://github.com/pulakeshupadhyaya/doubly-robust-vfl}.

\subsection*{Acknowledgments}
This research was supported by a Singapore Ministry of Education Academic Research Fund (AcRF) Tier 1 grant.

\subsection*{AI use statement}
We used generative AI tools to design the experiments described in Section~4 and the appendices, to implement DC-QE for the comparison in Appendix~\ref{app:comparison}, to draft parts of the revised text, including the proofs of Theorem~\ref{thm:dr} and Proposition~\ref{prop:consistency}, and to develop the outer experiment code that executes our core implementation with varying parameters and generates the corresponding figures and tables. The core implementation of the method was developed by the authors; the outer code also contains a faster, numerically equivalent version of the authors' Newton loop, used for the larger sample sizes. In addition, we utilized generative AI to assess the consistency and clarity of notations. All AI-assisted work was thoroughly reviewed: the AI-generated experiment code interfaces with the authors' implementation, and the authors evaluated both its outputs and the AI-organized text. We assume full responsibility for the final content of this work.

\bibliography{ref.bib}

\clearpage
\appendix
\renewcommand{\thetable}{A\arabic{table}}
\setcounter{table}{0}

\section{Ablation studies}\label{app:ablations}
We conducted three ablation studies using the synthetic data described in Section~\ref{sec:experiments}. For each study, we generated 20 replicates, each with $n=2000$ units drawn without replacement from a population of 50,000. The experimental setup included $m=5$ clients, five-fold cross-fitting, and, unless specified, $\lambda_a=10$ and $\lambda_y=0.1$. The nuisance models were fitted using the federated procedure; as established in Lemma~\ref{lem:equiv}, the pooled estimator produces identical estimates. For each table entry, we give the mean bias (defined as the estimate minus the replicate's sample ATE) from the 20 replicates, along with its Monte Carlo standard error, calculated as SD divided by the square root of 20 and given in parentheses.
For $m=5$, the clients are assigned these sets: $\{X^{(1)},\dots,X^{(4)}\}$, $\{X^{(5)},\dots,X^{(8)}\}$, $\{X^{(9)},\dots,X^{(12)}\}$, $\{X^{(13)},\dots,X^{(16)}\}$, and $\{X^{(17)},\dots,X^{(20)}\}$. The four confounders, $X^{(1)}$, $X^{(6)}$, $X^{(11)}$, and $X^{(16)}$, are distributed so that each is held by one of clients 1 through 4, one confounder per client. Client 5 holds only the predictor $X^{(17)}$, which is associated solely with the outcome. The intercept column is held once, by the first participating client, in every configuration; when all clients participate this is client~1.
\subsection{Client dropout}
Table~\ref{tab:abl_dropout} compares the federated estimator with analyses restricted to certain clients, looking at each client separately and at all clients except one. The federated estimator remains unbiased, while analyses based on a single client show considerable bias, ranging from $0.45$ to $1.13$. Most single-client analyses are as biased as the unadjusted difference in means, and one is nearly twice as biased. Excluding client 5, who has no confounder, causes no bias. However, omitting a client with a confounder results in bias proportional to the confounder's strength. For example, removing $X^{(1)}$ or $X^{(6)}$, both standard normal variables affecting the treatment effect, leads to biases of $+1.18$ and $-0.44$, respectively. In contrast, removing $X^{(16)}$ or $X^{(11)}$, which are $\mathrm{Unif}(0,1)$ variables with small coefficients, has minimal impact ($-0.06$ and $-0.01$). Averaging the five single-client estimates would still leave a bias of $+0.46$. Therefore, adjusting for all clients' combined features is essential when a strong confounder is held by a single client.
\begin{table}[h]
\centering
\small
\begin{tabular}{llcc}
\toprule
Clients used & Confounders missing & Bias (SE) & SD \\
\midrule
All clients (federated) & none & $-0.019$ $(0.019)$ & $0.086$ \\
All but client 5 & none & $-0.033$ $(0.020)$ & $0.091$ \\
All but client 3 & $X^{(11)}$ & $-0.008$ $(0.019)$ & $0.084$ \\
All but client 4 & $X^{(16)}$ & $-0.058$ $(0.021)$ & $0.094$ \\
All but client 2 & $X^{(6)}$ & $-0.435$ $(0.067)$ & $0.301$ \\
All but client 1 & $X^{(1)}$ & $+1.180$ $(0.060)$ & $0.270$ \\
\midrule
Only client 1 & $X^{(6)},X^{(11)},X^{(16)}$ & $-0.454$ $(0.062)$ & $0.276$ \\
Only client 2 & $X^{(1)},X^{(11)},X^{(16)}$ & $+1.135$ $(0.062)$ & $0.277$ \\
Only client 3 & $X^{(1)},X^{(6)},X^{(16)}$ & $+0.516$ $(0.089)$ & $0.396$ \\
Only client 4 & $X^{(1)},X^{(6)},X^{(11)}$ & $+0.567$ $(0.083)$ & $0.372$ \\
Only client 5 & all four & $+0.541$ $(0.082)$ & $0.366$ \\
\midrule
Unadjusted (difference in means) & all four & $+0.534$ $(0.082)$ & $0.369$ \\
\bottomrule
\end{tabular}

\caption{Client dropout: bias of the AIPW estimator when only some clients participate ($n=2000$, 20 replicates).}
\label{tab:abl_dropout}
\end{table}
\subsection{Double robustness}
The results for the scenario in Table~\ref{tab:abl_dr} align with Theorem~\ref{thm:dr}. In this experiment, the strong confounder $X^{(1)}$ is omitted from either the propensity model, the outcome model, both models, or neither. We compare AIPW with inverse probability weighting (IPW, defined as $n^{-1}\sum_i\{a'_iy_i/\hat\pi(x_i)-(1-a'_i)y_i/(1-\hat\pi(x_i))\}$, where $a'_i=\mathbb{I}\{a_i=1\}$) and outcome regression (OR, given by $n^{-1}\sum_i\{\hat\mu_1(x_i)-\hat\mu_{-1}(x_i)\}$), all computed using the same cross-fitted nuisance estimates. Omitting $X^{(1)}$ from only one model requires client~1 to submit two Gram matrices, one with and one without that covariate. When the propensity model is misspecified, AIPW remains unbiased ($-0.012$), while IPW exhibits a bias of $+1.07$. If the outcome model is misspecified, AIPW reduces the bias of OR from $+1.15$ to $+0.06$, representing a 95\% reduction. When both models are misspecified, AIPW is also biased ($+1.17$).
Two effects based on finite samples can be observed. First, IPW shows a bias of $-0.12$ even when the propensity model is correctly specified; this occurs due to small errors in $\hat\pi$, likely caused by the ridge penalty pushing fitted logits towards zero and by clipping $\hat\pi$ to the interval $[0.01, 0.99]$. Second, if the outcome model is misspecified, AIPW still has a small positive bias of $+0.06$, about three standard errors. Although Theorem~\ref{thm:dr} ensures consistency here, the residual bias arises from the second-order interaction between errors in the outcome and propensity models, which also affects IPW. This bias decreases as $\hat\pi$ approaches $\pi$.
\begin{table}[h]
\centering
\small
\begin{tabular}{lccc}
\toprule
Nuisance specification & AIPW & IPW & OR \\
\midrule
Both correct & $-0.019$ $(0.019)$ & $-0.122$ $(0.033)$ & $-0.012$ $(0.021)$ \\
Propensity omits $X^{(1)}$ & $-0.012$ $(0.021)$ & $+1.069$ $(0.035)$ & $-0.012$ $(0.021)$ \\
Outcome omits $X^{(1)}$ & $+0.057$ $(0.018)$ & $-0.122$ $(0.033)$ & $+1.153$ $(0.026)$ \\
Both omit $X^{(1)}$ & $+1.169$ $(0.026)$ & $+1.069$ $(0.035)$ & $+1.153$ $(0.026)$ \\
\bottomrule
\end{tabular}

\caption{Double robustness: bias of AIPW, IPW and outcome regression (OR) when the confounder $X^{(1)}$ is omitted from one or both nuisance models ($n=2000$, 20 replicates).}
\label{tab:abl_dr}
\end{table}
\subsection{Regularization}
Table~\ref{tab:abl_lambda} shows results for $\lambda_a$ and $\lambda_y$ varied across four orders of magnitude. The bias of the AIPW estimator stays between $-0.017$ and $-0.040$, consistently within about two standard errors of zero. Its standard deviation ranges from 0.086 to 0.089. Only in the most strongly regularized scenario ($\lambda_a=100$, $\lambda_y=10$) does the bias approach two standard errors. The parameter values used in the main analysis ($\lambda_a=10$, $\lambda_y=0.1$) lie within the flat region, indicating that the conclusions of Section~\ref{sec:experiments} are robust to this choice.
\begin{table}[h]
\centering
\small
\begin{tabular}{lcccc}
\toprule
& \multicolumn{4}{c}{$\lambda_y$} \\
\cmidrule(lr){2-5}
$\lambda_a$ & $0.01$ & $0.1$ & $1$ & $10$ \\
\midrule
$0.1$ & $-0.018$ $(0.019)$ & $-0.018$ $(0.019)$ & $-0.019$ $(0.019)$ & $-0.021$ $(0.020)$ \\
$1$ & $-0.018$ $(0.019)$ & $-0.018$ $(0.019)$ & $-0.019$ $(0.019)$ & $-0.023$ $(0.020)$ \\
$10$ & $-0.019$ $(0.019)$ & $-0.019$ $(0.019)$ & $-0.021$ $(0.019)$ & $-0.034$ $(0.019)$ \\
$100$ & $-0.017$ $(0.020)$ & $-0.017$ $(0.020)$ & $-0.020$ $(0.020)$ & $-0.040$ $(0.020)$ \\
\bottomrule
\end{tabular}

\caption{Regularization: bias of the AIPW estimator over a grid of penalties ($n=2000$, 20 replicates).}
\label{tab:abl_lambda}
\end{table}

\section{Details of the synthetic design}\label{app:dgp}
The propensity score is $\operatorname{logit}\pi(X)=-0.3+0.7X^{(1)}-X^{(6)}+0.3X^{(11)}+0.7X^{(16)}+\xi$, where $\xi\sim\mathcal{N}(0,0.1^2)$ is independent of the other variables, so the linear logistic model is correct up to this small perturbation. The control-arm mean is
\[
\mu_{-1}(X)=3+0.7X^{(1)}+1.3X^{(6)}+0.3X^{(11)}-0.7X^{(16)}+4X^{(2)}-8X^{(7)}+2X^{(12)}-2X^{(17)},
\]
the treated-arm mean is $\mu_1(X)=\mu_{-1}(X)+5(1+0.5X^{(1)}-0.3X^{(6)})$, and the outcome noise is $\mathcal{N}(0,2^2)$. For both datasets, the covariates are divided in their listed order into $m$ consecutive blocks whose sizes differ by at most one, with larger blocks first. For the synthetic data the block sizes are $(10,10)$ for $m=2$, $(4,4,4,4,4)$ for $m=5$ and $(3,3,3,3,2,2,2,2)$ for $m=8$; for IHDP they are $(13,12)$, $(5,5,5,5,5)$ and $(4,3,3,3,3,3,3,3)$. Client~1 also holds the intercept column.

\section{Confidence-interval coverage}\label{app:coverage}
Table~\ref{tab:coverage} reports the coverage of nominal 95\% Wald intervals $\hat\theta_{\mathrm{AIPW}}\pm1.96\sqrt{\hat V/n}$ (Proposition~\ref{prop:consistency}) for the population ATE over 200 replicates. On the synthetic data, where the linear models are correct, coverage is within one standard error of 95\% at every $n$, and the interval length halves from $n=500$ to $n=2000$, as the $n^{-1/2}$ rate predicts. On IHDP coverage is only 79\%: the control-arm outcome model is misspecified, so the conditions of Proposition~\ref{prop:consistency} fail, the estimate is biased, and the estimated standard error is too small.

\begin{table}[H]
\centering\small
\begin{tabular}{lcccccc}
\toprule
Dataset & $n$ & Coverage, \% (SE) & Mean length & Bias & SD of $\hat\theta$ & Mean estimated SE \\
\midrule
Synthetic & 500 & $94.0$ $(1.7)$ & $1.00$ & $+0.005$ & $0.246$ & $0.254$ \\
Synthetic & 1000 & $94.5$ $(1.6)$ & $0.71$ & $+0.031$ & $0.189$ & $0.181$ \\
Synthetic & 2000 & $95.0$ $(1.5)$ & $0.50$ & $+0.010$ & $0.135$ & $0.129$ \\
IHDP & 747 & $79.0$ $(2.9)$ & $0.45$ & $-0.110$ & $0.139$ & $0.115$ \\
\bottomrule
\end{tabular}

\caption{Coverage and length of nominal 95\% intervals over 200 replicates ($m=5$, five folds). The standard error of the coverage is in parentheses. For IHDP, the target is the ATE of the 747 units from which the bootstrap samples are drawn.}
\label{tab:coverage}
\end{table}

\paragraph{Duplicate units in IHDP.} A bootstrap sample contains copies of the same unit, which cross-fitting can place in both training and held-out folds. Keeping all copies in one fold, on the same 20 samples as Table~\ref{tab:ate_vs_n}, changes the bias from $-0.146$ (standard error 0.026) to $-0.164$ (0.029), so the duplicates do not explain the IHDP bias. Using the 747 distinct units once each, over 20 random fold assignments, gives a bias of $-0.086$.

\section{Comparison with existing vertical methods}\label{app:comparison}
\paragraph{What is shared and what is guaranteed.} Table~\ref{tab:methods} summarizes the differences. In data collaboration quasi-experiments (DC-QE) \citep{Kawamata2024}, each party sends dimension-reduced representations of its covariates and of a shared artificial dataset; an analyst aligns the representations, fits a propensity model and applies matching or inverse probability weighting (IPW). Its double machine learning extension \citep{Kawamata2026} targets conditional effects from the same kind of representation. VFCI \citep{Zhou_Huang_Xu_Hu_Chen_Wang_Jiang_2026} trains neural outcome models by split learning. This can represent nonlinear outcomes and individual effects, but it exchanges intermediate representations and gradients throughout training. The horizontal methods FedCI \citep{Vo2022FedCI} and CausalRFF \citep{Vo2022CausalRFF} also use kernels, but combine sites that observe the same covariates on different individuals. They do not apply when the confounders of one individual are split across parties. Conversely, our method does not handle differences between the populations of different sites, which CausalRFF does.

\begin{table}[H]
\centering\small
\begin{tabular}{p{0.16\textwidth}p{0.25\textwidth}p{0.25\textwidth}p{0.22\textwidth}}
\toprule
& Federated AIPW & DC-QE & VFCI \\
\midrule
Estimator & AIPW & Matching or IPW & Neural outcome models \\
Equal to its pooled version & Yes, for every partition & IPW only, without dimension reduction & No \\
Double robustness & Yes (Theorem~\ref{thm:dr}) & No; relies on the propensity model & Not established \\
Communication & One round, $O(n^2)$, or $O(nr)$ with Nystr\"om & One round, $O(n\tilde m)$ for dimension $\tilde m$ & Throughout training \\
Analyst sees & $\mathbf{K}$, which determines $\mathbf{X}$ up to rotation & Reduced representations from each party & Intermediate representations \\
\bottomrule
\end{tabular}
\caption{Comparison of methods for vertically partitioned covariates.}
\label{tab:methods}
\end{table}

\paragraph{Relation to regression and propensity score methods for vertically partitioned data.} VERTIGO \citep{Li2016Vertigo} and VERTIGO-CI \citep{kim2021vertical} recover the pooled logistic regression from Gram matrices, and we use the same dual formulation for the propensity model. They stop at the regression coefficients; we add the outcome models, cross-fitting and the influence-function correction that turn these fits into a doubly robust effect estimate with a confidence interval. \citet{Deng2020} use such regressions for inverse probability weighting with missing data, which, unlike AIPW, relies on the weighting model alone. \citet{Bohn2017} fit propensity scores separately at each party or pass a score from one party to the next. Only scores leave each party, which discloses less than a Gram matrix, but the estimates are close to the pooled ones rather than equal to them.

\paragraph{Low-rank approximation and DC-QE on synthetic data.} Table~\ref{tab:lowrank} compares exact federated AIPW, federated AIPW with a Nystr\"om approximation from $r$ random landmark units, and DC-QE with IPW, in terms of bias and root mean squared error (RMSE). All use the 20 replicates, partition ($m=5$, four covariates per client) and target of Figure~\ref{fig:ate_vs_n}. The DC-QE code is available only on request from its authors, so this is our implementation; on Experiment~I of \citet{Kawamata2024}, its average estimates agree with the published values to within sampling error. The dimension is $r$ for Nystr\"om and the total dimension over clients for DC-QE, whose default reduction is principal component analysis (PCA). We also include the bootstrap-based reduction of \citet{Nakayama2025}, which was studied on horizontally partitioned data and which we adapt to vertical data; that paper does not state the subsample ratio, and we use 0.5.

With $r\ge21$, the rank of $\mathbf{K}$, the Nystr\"om estimate equals the exact one. Rank 20 is close to it, rank 15 has up to 2.3 times its RMSE, and ranks 5 and 10 are unreliable. DC-QE with PCA has a large RMSE at every reduced dimension, because the principal components of independent covariates need not contain the confounders. The bootstrap-based reduction is better. At dimensions 5 and 10 it is also more accurate than the Nystr\"om version, because it chooses directions using the treatment, which every party must then receive; Nystr\"om landmarks need no treatment information. At dimension 15 the Nystr\"om version is more accurate, and the bootstrap-based reduction has 2.4 to 3.1 times the RMSE of the exact estimator. Without reduction (dimension 20), DC-QE equals pooled unpenalized IPW, and its RMSE is 1.7 to 2.7 times that of federated AIPW. That last difference comes from the outcome models in AIPW rather than from federation.

\begin{table}[H]
\centering\small
\setlength{\tabcolsep}{4pt}
\resizebox{\textwidth}{!}{\begin{tabular}{lccccc}
\toprule
Method & Dimension & $n=500$ & $n=1000$ & $n=2000$ & $n=5000$ \\
\midrule
Federated AIPW, exact & full & $0.248$ $(+0.036)$ & $0.187$ $(-0.082)$ & $0.121$ $(+0.021)$ & $0.075$ $(+0.024)$ \\
\midrule
Federated AIPW, Nystr\"om & 5 & $1.819$ $(+0.078)$ & $1.576$ $(+0.533)$ & $1.681$ $(+0.535)$ & $1.439$ $(+0.530)$ \\
 & 10 & $1.429$ $(-0.060)$ & $0.668$ $(+0.042)$ & $1.311$ $(+0.264)$ & $1.045$ $(+0.160)$ \\
 & 15 & $0.320$ $(-0.023)$ & $0.280$ $(-0.151)$ & $0.147$ $(+0.003)$ & $0.172$ $(-0.048)$ \\
 & 20 & $0.236$ $(-0.005)$ & $0.199$ $(-0.088)$ & $0.140$ $(+0.015)$ & $0.071$ $(+0.009)$ \\
 & 21 & $0.248$ $(+0.036)$ & $0.187$ $(-0.082)$ & $0.121$ $(+0.021)$ & $0.075$ $(+0.024)$ \\
 & 25 & $0.248$ $(+0.036)$ & $0.187$ $(-0.082)$ & $0.121$ $(+0.021)$ & $0.075$ $(+0.024)$ \\
\midrule
DC-QE & 5 & $1.841$ $(+0.091)$ & $2.008$ $(+0.495)$ & $1.494$ $(+0.176)$ & $1.904$ $(+0.832)$ \\
 & 10 & $2.102$ $(+0.537)$ & $2.222$ $(+0.248)$ & $1.956$ $(-0.478)$ & $1.852$ $(+0.658)$ \\
 & 15 & $1.935$ $(+0.546)$ & $1.892$ $(-0.218)$ & $1.831$ $(-0.313)$ & $1.708$ $(+0.416)$ \\
 & 20 & $0.594$ $(+0.133)$ & $0.383$ $(-0.255)$ & $0.326$ $(-0.102)$ & $0.128$ $(-0.035)$ \\
\midrule
DC-QE, reduction ratios of \citet{Kawamata2024} & 11 & $1.899$ $(+0.546)$ & $1.867$ $(-0.206)$ & $1.815$ $(-0.314)$ & $1.695$ $(+0.408)$ \\
\midrule
DC-QE, bootstrap reduction & 5 & $1.415$ $(+0.634)$ & $0.753$ $(-0.035)$ & $0.551$ $(+0.032)$ & $0.491$ $(-0.036)$ \\
 & 10 & $0.932$ $(+0.389)$ & $0.627$ $(-0.287)$ & $0.409$ $(-0.174)$ & $0.205$ $(-0.023)$ \\
 & 15 & $0.763$ $(+0.251)$ & $0.442$ $(-0.200)$ & $0.332$ $(-0.095)$ & $0.208$ $(-0.004)$ \\
\midrule
DC-QE, PCA and bootstrap reduction & 10 & $1.178$ $(+0.359)$ & $0.772$ $(-0.119)$ & $0.465$ $(-0.164)$ & $0.378$ $(-0.009)$ \\
 & 15 & $1.015$ $(+0.016)$ & $0.686$ $(-0.243)$ & $0.528$ $(-0.212)$ & $0.198$ $(-0.028)$ \\
\bottomrule
\end{tabular}
}
\caption{Synthetic data: RMSE, with bias in parentheses, over 20 replicates. DC-QE rows are our implementation.}
\label{tab:lowrank}
\end{table}

\paragraph{DC-QE on IHDP.} The ranking reverses on IHDP (Table~\ref{tab:lowrank_ihdp}): DC-QE has a lower RMSE than federated AIPW at every dimension tried. The linear control-arm outcome model is misspecified here, so the outcome models that help on the synthetic data help less, and DC-QE does not penalize its propensity model, whereas we do. The Nystr\"om estimate at $r=26$, the number of columns including the intercept, is close but not equal to the exact one: some covariates are rare binary indicators, so random landmarks may not span the row space of $\mathbf{X}$.

\begin{table}[H]
\centering\small
\begin{tabular}{lcccc}
\toprule
Method & Dimension & Bias & SD & RMSE \\
\midrule
Federated AIPW, exact & full & $-0.146$ & $0.118$ & $0.186$ \\
\midrule
Federated AIPW, Nystr\"om & 5 & $-0.519$ & $0.261$ & $0.578$ \\
 & 10 & $-0.330$ & $0.165$ & $0.367$ \\
 & 15 & $-0.279$ & $0.170$ & $0.324$ \\
 & 20 & $-0.244$ & $0.165$ & $0.292$ \\
 & 25 & $-0.208$ & $0.152$ & $0.255$ \\
 & 26 & $-0.163$ & $0.130$ & $0.206$ \\
 & 30 & $-0.154$ & $0.129$ & $0.198$ \\
\midrule
DC-QE & 5 & $-0.128$ & $0.095$ & $0.158$ \\
 & 10 & $-0.126$ & $0.099$ & $0.159$ \\
 & 15 & $-0.086$ & $0.098$ & $0.128$ \\
 & 20 & $-0.012$ & $0.098$ & $0.096$ \\
 & 25 & $-0.013$ & $0.105$ & $0.104$ \\
\bottomrule
\end{tabular}

\caption{IHDP: 20 bootstrap samples of $n=747$, $m=5$. DC-QE rows are our implementation.}
\label{tab:lowrank_ihdp}
\end{table}

\paragraph{VFCI on IHDP.} Table~\ref{tab:vfci} follows the evaluation of \citet{Zhou_Huang_Xu_Hu_Chen_Wang_Jiang_2026}: 100 random splits into 80\% training and 20\% test units, with metrics computed on the test units. The VFCI values are those published by its authors. The splits differ, and that paper does not state which outcome realizations were used, so the comparison is indicative only. The plug-in ATE error of our outcome models is similar to that of VFCI with DragonNet and smaller than with DCN-PD. Our individual-effect error is the lowest, while DCN-PD has a slightly lower factual error. The AIPW estimate is more variable here because it uses only about 150 test units; the cross-fitted estimator used elsewhere in this paper averages over all units, and its absolute error on the IHDP samples of Table~\ref{tab:ate_vs_k} is $0.11\pm0.08$. Neural methods such as VFCI may be preferable for highly nonlinear or high-dimensional problems, at the cost of exact recovery of the pooled estimate and of the inferential guarantees used here.

\begin{table}[H]
\centering\small
\begin{tabular}{lccc}
\toprule
Method & Factual MSE & $\sqrt{\mathrm{PEHE}}$ & ATE error \\
\midrule
Federated AIPW, 2 or 4 clients & $1.33\pm0.16$ & $0.76\pm0.12$ & $0.10\pm0.07$ (plug-in), $0.18\pm0.15$ (AIPW) \\
VFCI DragonNet, 2 clients & $1.60\pm0.16$ & $0.93\pm0.07$ & $0.09\pm0.05$ \\
VFCI DragonNet, 4 clients & $1.61\pm0.16$ & $0.96\pm0.05$ & $0.12\pm0.06$ \\
VFCI DCN-PD, 2 clients & $1.28\pm0.19$ & $0.84\pm0.04$ & $0.72\pm0.04$ \\
VFCI DCN-PD, 4 clients & $1.29\pm0.17$ & $0.84\pm0.05$ & $0.75\pm0.05$ \\
\bottomrule
\end{tabular}
\caption{IHDP under the evaluation protocol of VFCI (mean $\pm$ SD over 100 splits). MSE is the mean squared error of the factual outcome; PEHE, the precision in estimation of heterogeneous effects, is the mean squared error of the predicted individual effects; the ATE error is absolute. DragonNet and DCN-PD are the two neural networks used in VFCI.}
\label{tab:vfci}
\end{table}

\section{Nonlinear response surfaces}\label{app:nonlinear}
The server can form nonlinear kernels from the aggregate $\mathbf{K}$ without further communication (Section~\ref{sec:discussion}). Since $\mathbf{K}$ includes the intercept, the elementwise square $\mathbf{K}\circ\mathbf{K}$ is the quadratic kernel $(1+\langle x,x'\rangle)^2$. For the Gaussian kernel we use $1+\exp(-\|x-x'\|^2/h^2)$, with $h^2$ the median squared distance. We compare these with the linear kernel and with a quadratic kernel computed within each client and then summed over clients, which is additive across clients. The penalties are unchanged and not tuned. Table~\ref{tab:nonlinear} gives the results.

\begin{table}[H]
\centering\small
\begin{tabular}{lcccc}
\toprule
Kernel & Linear & Nonlinear outcome & Within client & Across clients \\
\midrule
Unadjusted difference in means & $+0.37$ $(0.58)$ & $+0.56$ $(0.74)$ & $+1.63$ $(1.70)$ & $+1.24$ $(1.28)$ \\
Linear & $+0.01$ $(0.10)$ & $+0.01$ $(0.25)$ & $+1.94$ $(1.96)$ & $+1.61$ $(1.63)$ \\
Quadratic within each client only & $+0.02$ $(0.11)$ & $-0.06$ $(0.49)$ & $+0.06$ $(0.14)$ & $+1.92$ $(1.96)$ \\
Quadratic, from $\mathbf{K}$ & $-0.04$ $(0.26)$ & $+0.08$ $(0.23)$ & $+0.07$ $(0.23)$ & $+0.10$ $(0.27)$ \\
Gaussian, from $\mathbf{K}$ & $+0.06$ $(0.13)$ & $+0.05$ $(0.17)$ & $+0.30$ $(0.32)$ & $+0.24$ $(0.27)$ \\
\bottomrule
\end{tabular}

\caption{Nonlinear surfaces: bias of AIPW, with RMSE in parentheses ($n=2000$, 20 replicates, $m=5$).}
\label{tab:nonlinear}
\end{table}

We use the design of Appendix~\ref{app:dgp} without $\xi$, and four surfaces: the original linear one; a \emph{nonlinear outcome} with $2(X^{(1)})^2+2X^{(1)}X^{(6)}$ added to both arms and an unchanged propensity score; \emph{within client}, with $0.5\{(X^{(1)})^2-1\}$ added to the logit and $2(X^{(1)})^2$ to both arms; and \emph{across clients}, with $0.7X^{(1)}X^{(6)}$ added to the logit and $2X^{(1)}X^{(6)}$ to both arms. Clients~1 and~2 hold $X^{(1)}$ and $X^{(6)}$, respectively.

Table~\ref{tab:nonlinear} shows three things. First, if only the outcome is nonlinear, the linear kernel remains nearly unbiased because the propensity model is correct, as Theorem~\ref{thm:dr} predicts. Second, if the same nonlinear term enters both models, the linear kernel is as biased as no adjustment or worse. Third, the within-client quadratic kernel corrects confounding through a feature of one client but not through a product of features from two clients; the quadratic kernel formed from $\mathbf{K}$ corrects most of both. This last difference is specific to vertical partitioning. The quadratic kernel matches the form of these surfaces, which favors it, and it costs precision when the truth is linear. The Gaussian kernel, which does not match them, retains some bias at these penalties.

\section{Attacks and privacy noise}\label{app:privacy}
We assume an honest-but-curious server and clients: they follow the protocol but may analyze what they receive. The main attacks are as follows.
\begin{itemize}
\item \emph{Plaintext local Gram matrices.} If $\mathbf{K}_u$ is sent unprotected, an eigendecomposition gives $\mathbf{X}_u$ up to an orthogonal transformation. Secure aggregation prevents this.
\item \emph{Collusion.} A client that colludes with the server can subtract its own $\mathbf{K}_u$ from $\mathbf{K}$. With $m=2$ this reveals the other client's Gram matrix; in general, $m-1$ colluding clients reveal that of the remaining one.
\item \emph{Known units.} If the server knows the covariates of some units and their rows span $\mathbb{R}^d$, the inner products of any other unit with these units form a linear system that determines its covariates. As few as $d$ known units suffice.
\item \emph{Structured covariates.} Binary or sparse covariates restrict the possible orthogonal transformations, so $\mathbf{X}$ may be recoverable without known units.
\item \emph{Linkage and membership.} $\mathbf{K}$ gives all distances between units, so units with the same or similar covariates can be identified and linked to $\mathbf{a}$ and $\mathbf{y}$. A server that knows a person's covariates can also test whether that person is in the cohort, for example by comparing their squared norm with the diagonal of $\mathbf{K}$.
\end{itemize}
Releasing $\mathbf{K}$ therefore requires a server trusted to the extent stated in Section~\ref{sec:discussion}. A Nystr\"om block $\mathbf{K}_{\cdot,L}$ that represents $\mathbf{K}$ exactly reduces communication but not this leakage.

\paragraph{Noise on the Gram matrix.} Table~\ref{tab:noise} shows the effect of adding independent $\mathcal{N}(0,\tau^2)$ noise to the entries of the upper triangle of $\mathbf{K}$, mirrored below the diagonal. The server keeps the 21 leading eigenpairs of the noisy matrix, which removes most of the noise. The estimate is nearly unaffected up to $\tau=3$ and is worse than no adjustment at $\tau=100$. If $\|x\|\le B$, replacing one unit changes the released triangle by at most $2B^2\sqrt n$ in Euclidean norm, so the standard Gaussian mechanism with privacy parameters $(1,10^{-5})$ needs $\tau\approx4.8\cdot2B^2\sqrt n$. With $B^2=47$, the largest squared norm in our samples, and $n=2000$, this is about $2\times10^4$, some 200 times the level at which the estimate already fails. Noise small enough to keep the estimate useful therefore gives no meaningful formal guarantee.

\begin{table}[H]
\centering\small
\begin{tabular}{lccc}
\toprule
Noise SD $\tau$ & Bias & SD & RMSE \\
\midrule
$0$ & $+0.021$ & $0.123$ & $0.121$ \\
$0.1$ & $+0.023$ & $0.124$ & $0.123$ \\
$1$ & $-0.009$ & $0.131$ & $0.128$ \\
$3$ & $-0.028$ & $0.137$ & $0.136$ \\
$10$ & $-0.012$ & $0.180$ & $0.175$ \\
$30$ & $+0.262$ & $0.315$ & $0.404$ \\
$100$ & $+0.994$ & $0.410$ & $1.071$ \\
\midrule
Unadjusted & $+0.713$ & $0.360$ & $0.795$ \\
\bottomrule
\end{tabular}

\caption{Noise added to $\mathbf{K}$: bias, SD and RMSE of federated AIPW (synthetic data, $n=2000$, 20 replicates). The average squared norm $\mathbf{K}_{ii}$ is 14.4.}
\label{tab:noise}
\end{table}

\section{Computation and communication}\label{app:runtime}
Table~\ref{tab:runtime} compares the cost of one cross-fitted estimate with the centralized analysis. The pooled estimator works with a $d\times d$ system and takes milliseconds. The exact federated estimator solves $n\times n$ systems at the server, and this is the price of not sharing $\mathbf{X}$ directly. Client computation is negligible. With $r=25$ random landmarks, the Nystr\"om version returns the same estimate on these data (to within $10^{-10}$), takes about as long as the pooled analysis, and reduces the upload per client at $n=5000$ from 100\,MB to 1\,MB.

These timings use a server that works from $\mathbf{K}$ alone, exactly as in Algorithm~\ref{alg:vfl_causal}. The experiments of Section~\ref{sec:experiments} used an earlier implementation that forms held-out predictions from per-client coefficients, which is mathematically equivalent; the two agree to within $10^{-12}$ on 15 replicates with $n$ up to 2000. The faster Newton loop mentioned in the AI use statement applies the same update (\ref{Newton Step}), but builds the Hessian elementwise, solves a linear system instead of inverting $\mathbf{H}$, and stops at convergence.

\begin{table}[H]
\centering\small
\begin{tabular}{rcccccc}
\toprule
& Pooled & \multicolumn{3}{c}{Federated, exact} & \multicolumn{2}{c}{Federated, Nystr\"om $r=25$} \\ \cmidrule(lr){2-2}\cmidrule(lr){3-5}\cmidrule(lr){6-7}
$n$ & time (s) & client (s) & server (s) & upload (MB) & server (s) & upload (MB) \\
\midrule
500 & $0.006$ & $<0.001$ & $0.046$ & $1$ & $0.001$ & $0.1$ \\
1000 & $0.006$ & $<0.001$ & $0.337$ & $4$ & $0.002$ & $0.2$ \\
2000 & $0.007$ & $0.001$ & $1.4$ & $16$ & $0.002$ & $0.4$ \\
5000 & $0.010$ & $0.007$ & $13.6$ & $100$ & $0.005$ & $1.0$ \\
10000 & $0.021$ & $0.058$ & $70.7$ & $400$ & $0.009$ & $2.0$ \\
\bottomrule
\end{tabular}

\caption{Time for one five-fold cross-fitted estimate on a laptop CPU (synthetic data, $m=5$; median of three replicates, one for $n=10{,}000$). Client time is that of the slowest client. Upload is per client, in double precision, and excludes the overhead of secure aggregation or encryption, which we did not measure.}
\label{tab:runtime}
\end{table}

\typeout{get arXiv to do 4 passes: Label(s) may have changed. Rerun}
\end{document}